\documentclass{article} 
\usepackage{iclr2027_conference,times}

\usepackage{amsmath,amsfonts,bm}

\def\Secref#1{Section~\ref{#1}}

\def\eqref#1{equation~\ref{#1}}

\def\1{\bm{1}}

\DeclareMathAlphabet{\mathsfit}{\encodingdefault}{\sfdefault}{m}{sl}
\SetMathAlphabet{\mathsfit}{bold}{\encodingdefault}{\sfdefault}{bx}{n}

\usepackage{hyperref}
\usepackage{url}
\usepackage[T1]{fontenc}
\usepackage{graphicx}
\usepackage{amsmath}
\usepackage{amssymb}
\usepackage{booktabs}
\usepackage{multirow}
\usepackage{xcolor}
\usepackage{capt-of}

\graphicspath{{figures/}}

\newcommand{\globalanchor}{\mathcal{A}_{\mathrm{G}}}
\newcommand{\localanchor}{\mathcal{A}_{\mathrm{L}}}
\newcommand{\obs}{o_t}
\newcommand{\act}{a_t}
\newcommand{\subins}{\ell_t}
\newcommand{\wpt}{w_t}
\newcommand{\graphmem}{\mathcal{G}}
\newcommand{\method}{\textsc{AnchorNav}}

\title{\method: Long-Horizon 3D Game Navigation with Persistent Memory and Waypoint-Conditioned Control}

\author{%
  Xianghui Ze\textsuperscript{1}, \quad Jiayu Ying\textsuperscript{2}, \quad Xin Jiang\textsuperscript{1}, \quad Xusen Guo\textsuperscript{3},
  Miaokun Chen\textsuperscript{4}, \quad Zixing Guo\textsuperscript{1}, \\
  \bfseries Shaoguo Wen\textsuperscript{1}, \quad Yijiao Zhu\textsuperscript{1},
  Zhibin Wang\textsuperscript{1}, \quad Xinyan Chen\textsuperscript{1}, \quad Tianle Feng\textsuperscript{1}, \quad Xin Zheng\textsuperscript{1}, \\
  \bfseries Jianyu Wu\textsuperscript{1}, \quad Wen Gao\textsuperscript{1}\thanks{Project leader}, \quad Junle Wang\textsuperscript{1}\footnotemark[1], \quad Xin Tan\textsuperscript{2}\thanks{Corresponding author} \\
  \textsuperscript{1}Tencent Turing Lab, \quad \textsuperscript{2}East China Normal University, \\
  \textsuperscript{3}Hong Kong University of Science and Technology, \quad \textsuperscript{4}Wuhan University \\
}

\iclrfinalcopy 
\begin{document}

\maketitle

\begin{abstract}
Recent advances in multimodal agents have steadily improved autonomous game-playing, yet reliable long-range navigation in photorealistic 3D games remains challenging due to open terrain, extended horizons, and the absence of privileged localization.
Here we present \method, a \textit{Vision-Language-Navigation} framework built around two complementary anchors: a local visual anchor for grounding route-level decisions into short-horizon actions, and a persistent global anchor for maintaining spatial consistency over time. The local anchor projects the next navigation target into the current view as a 2D waypoint, which guides a waypoint-conditioned visuomotor controller together with the language instruction. 
The global anchor is provided by a persistent topological memory, where visual place recognition periodically re-anchors visual odometry to previously established locations.
In photorealistic 3D games, \method{} effectively completes long-horizon navigation and remains competitive on RxR under the VLN-CE protocol. A demonstration website is available at \url{https://tencent.github.io/AnchorNavPage/}
\end{abstract}

\section{Introduction}
\begin{figure*}[t]
  \centering
  \includegraphics[trim={0cm 0.8cm 0cm 1cm}, width=\textwidth]{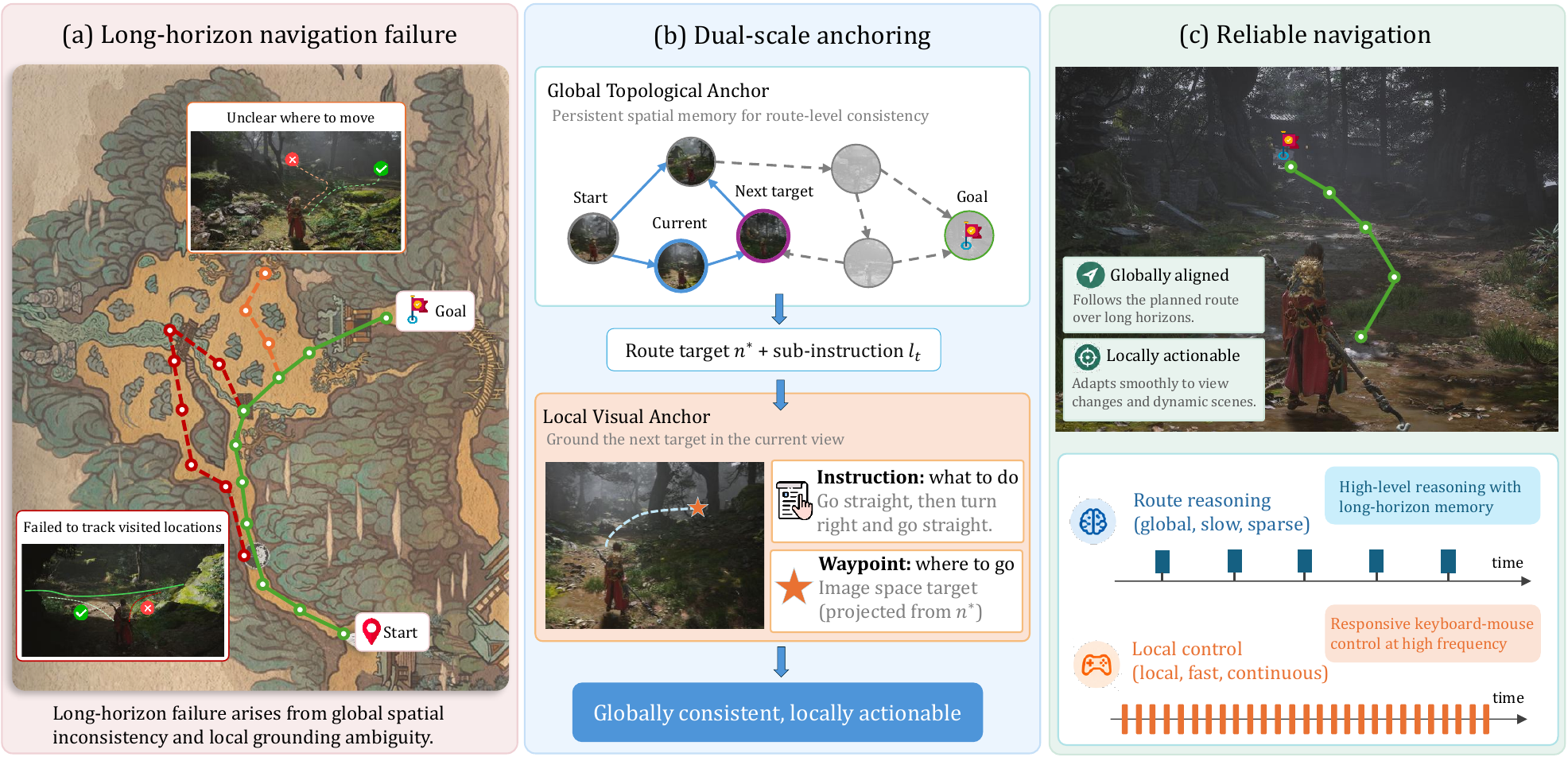}
 \caption{\textbf{Dual-scale anchoring for long-horizon game navigation.}
    (a) Long-horizon failure arises from global spatial inconsistency and local grounding ambiguity; the map is shown only for illustration and is not available to the agent.
    (b) \method{} combines a persistent global topological anchor with a local image-space waypoint.
    (c) Together, they enable globally aligned navigation and responsive local control across two timescales.}
  \label{fig:figure1}
  \vspace{-3mm}
\end{figure*}

General-purpose multimodal agents can increasingly follow natural-language instructions, interpret rendered observations, and act through native control interfaces in complex 3D games \citep{cradle2025,sima2_2025}. Reliable navigation is a fundamental capability underlying many such tasks.To explore unfamiliar areas, interact with distant objects, or accomplish long-horizon objectives, an agent must often traverse environments far beyond its immediate field of view. In 3D games, this long-range navigation is especially challenging without privileged maps, forcing the agent to rely solely on visual observations. This challenge is compounded by the limited spatial reasoning and memory of current VLMs over long navigation horizons \citep{qiao2025navbench,xu2025spatialbench,zhu2026mindoverspace}. As a result, agents may lose track of previously visited locations, repeatedly backtrack, and fail to maintain consistent progress toward distant goals \citep{zhang2026dartvln}, as illustrated in Fig.~\ref{fig:figure1}(a).
 
These failure modes can be traced to two complementary challenges in long-horizon navigation. \emph{Globally}, the agent must maintain a persistent spatial reference that preserves where it has been and where it is despite limited visual history and localization drift. \emph{Locally}, it must ground the next route-level target into an unambiguous direction of motion in the current view. Existing game agents improve long-horizon behavior through planning, skill libraries, and multimodal memory \citep{voyager2024,jarvis2023,cradle2025,sima2_2025}, while video-based VLN methods extend temporal context for navigation \citep{navid2024,uninavid2024,streamvln2025}. However, temporal context alone does not provide a persistent global spatial reference, and route-level instructions may remain geometrically ambiguous in the current view. Reliable long-horizon navigation therefore requires both global spatial anchoring and local visual grounding.

To address these challenges, we introduce \method{}, a vision-language-navigation system for long-horizon navigation in 3D games based on \emph{dual-scale anchoring}. As shown in Fig.~\ref{fig:figure1}(b), \method{} establishes complementary spatial references at global and local scales. At the global scale, it builds a persistent topological memory from streaming or offline gameplay videos and periodically re-anchors online motion estimates through visual place recognition and visual odometry, preserving route consistency over extended trajectories. At the local scale, it projects the next topological target into the current view as a 2D waypoint paired with a natural-language sub-instruction, providing explicit guidance for visuomotor control. The system further operates at two timescales, with slower route-level reasoning updating global navigation decisions and fast local control continuously reacting to the current observation. As illustrated in Fig.~\ref{fig:figure1}(c), this design couples long-term spatial consistency with responsive local control, enabling reliable real-time navigation through native keyboard--mouse actions.

\begin{itemize}
    \item We introduce a global anchoring mechanism based on persistent topological memory.
    An offline video-derived graph provides cross-episode spatial knowledge, and visual place recognition periodically re-anchors visual odometry, maintaining long-range consistency without privileged localization.
    \item We develop a local anchoring mechanism via a language-waypoint interface.
    The next navigation target is projected as a 2D waypoint onto the current frame, and together with a language sub-instruction, it guides a waypoint-conditioned fast system that converts both channels into native game controls.
    \item We provide a multi-track empirical study in a photorealistic open-world game, covering cross-area instruction following, long-horizon traversal and coverage, a reference comparison on RxR under the VLN-CE setting, and targeted ablations of the memory bundle and each interface channel.
\end{itemize}

\section{Related Work}

\paragraph{Generalist game agents and long-horizon navigation.}
Recent game agents combine multimodal perception, language reasoning, memory, planning, and action generation to operate in complex interactive environments. MineDojo \citep{minedojo2022}, Voyager \citep{voyager2024}, and JARVIS-1 \citep{jarvis2023} study open-ended instruction following, skill acquisition, and memory-augmented planning in Minecraft, while SIMA \citep{sima2024} and Cradle \citep{cradle2025} extend such capabilities to diverse 3D worlds and commercial games through rendered observations and native control interfaces. More recent systems such as SIMA 2 \citep{sima2_2025} and Learning to Play \citep{learningtoplay2025} further improve multimodal reasoning and real-time gameplay. Despite this progress, reliable navigation over extended trajectories remains difficult when no privileged pose or map is available. Our work focuses specifically on the spatial consistency and grounding problems that arise in long-horizon game navigation.

\paragraph{Persistent spatial context and action grounding.}
Existing navigation methods address different parts of this problem. NaVid \citep{navid2024}, Uni-NaVid \citep{uninavid2024}, and StreamVLN \citep{streamvln2025} use egocentric histories to preserve temporal context, while MapNav \citep{mapnav2025} maintains more explicit spatial structure. ORB-SLAM \citep{murartal2015orbslam} and DROID-SLAM \citep{teed2021droidslam} provide continuous motion estimates, whereas AnyLoc \citep{keetha2023anyloc} offers sparse but stable visual place recognition; these two forms of localization are naturally complementary over long trajectories. At the control level, Continuous VLN \citep{krantz2020}, NaVILA \citep{navila2025}, SmartWay \citep{smartway2025}, and TAMPNav \citep{tampnav2026} use intermediate language commands or waypoints to bridge high-level planning and low-level execution. \method{} combines both through dual-scale anchoring, using a persistent topological memory for global consistency and an image-space waypoint for local grounding.

\section{Method}
\subsection{Problem formulation and dual-anchor overview}
Given a natural-language instruction $\mathcal{I}$, the agent observes only rendered RGB frames
$o_t\in\mathbb{R}^{H\times W\times3}$ and acts through the game's native keyboard--mouse interface.
Each action $a_t\in\mathcal{A}$ consists of relative mouse motion, mouse-button states, 
keyboard states, and an optional termination decision.

\begin{figure*}[t]
  \centering
  \includegraphics[trim={0cm 0.8cm 0cm 1cm}, width=\textwidth]{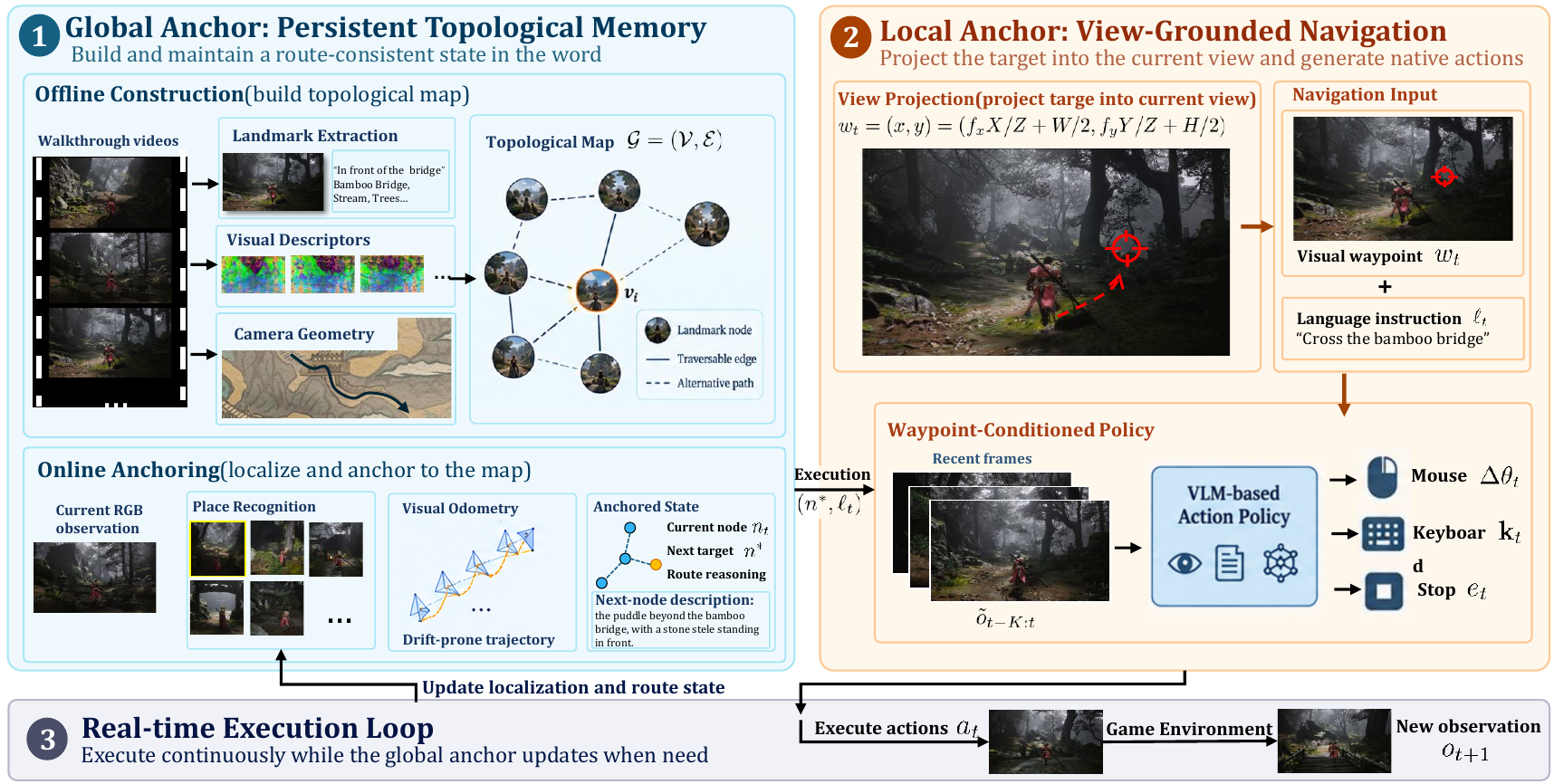}
  \caption{\textbf{Overview of \method{}.}
  The global anchor builds and maintains a persistent topological memory, localizes the agent, and selects the next route target. The local anchor projects that target into the current view as an image-space waypoint, renders it onto the input frames, and pairs it with a language sub-instruction for native keyboard--mouse control. The two anchors operate asynchronously: the local controller acts continuously, while localization and route state are updated when needed.}
  \label{fig:method}
  \vspace{-3mm}
\end{figure*}

As illustrated in Fig.~\ref{fig:method}, \method{} formulates long-horizon navigation around two
complementary spatial anchors.The \emph{global anchor} $\globalanchor$ maintains route-level 
consistency using persistent topological memory for continuous motion tracking. It estimates the current node $n_t$, selects 
the next route target $n^\ast$, and produces a semantic sub-instruction $\subins$. The \emph{local anchor} 
$\localanchor$ then grounds this target in the current view as a 2D waypoint $\wpt$ and converts 
$(\subins,\wpt)$ into native game actions:
\begin{equation}
  \begin{aligned}
    (n_t,n^\ast,\subins)
    &=\globalanchor\!\left(o_t,\mathcal{I},\graphmem\right),\\
    \wpt
    &=\operatorname{project}\!\left(n^\ast,o_t\right),\\
    \act
    &=\localanchor\!\left(
      \operatorname{render}(o_{t-K:t},\wpt),\subins
    \right).
  \end{aligned}
  \label{eq:system_factorization}
\end{equation}
\begin{equation}
  \begin{aligned}
    (n_t,n^\ast,\subins)
    &=\globalanchor\!\left(o_{t},\mathcal{I},\graphmem\right),\qquad
    \act=\localanchor\!\left(\operatorname{render}(o_t,n^\ast),o_{t-K:t},\subins\right).
  \end{aligned}
  \label{eq:system_factorization}
\end{equation}
Here $\graphmem$ denotes the persistent topological memory and $o_{t-K:t}$ is a
rolling window of $K$ frames. 
The global anchor updates route and localization state when needed, while the local anchor 
continuously executes toward the active target. This separation decouples slow route-level reasoning 
from fast view-grounded control, enabling responsive execution without sacrificing long-horizon consistency.


\subsection{Persistent global anchor}
\label{sec:global_anchor}

The global anchor builds and updates a reusable spatial reference from streaming or offline gameplay videos, 
while maintaining the agent's route state relative to this memory during execution. It combines place recognition 
for stable long-range re-localization with visual odometry for continuous local motion tracking. Together, they 
preserve route-level spatial consistency throughout long navigation horizons.

\paragraph{Geometry-guided topological memory.}
The memory externalizes spatial knowledge that a finite frame history cannot preserve, providing a global prior for route planning and visual references for re-localization.
For each environment, we construct a directed topological graph $\graphmem=(\mathcal{V},\mathcal{E})$ from offline walkthrough videos. Each node $v\in\mathcal{V}$ represents a landmark and stores semantic descriptions, nearby reference views, visual descriptors, and estimated camera geometry. Each edge $(u,v)\in\mathcal{E}$ represents an observed traversable transition together with its associated navigation information.

We begin by using a VLM \citep{team2023gemini} to identify landmarks in each video and annotate them with timestamps, names, notes, and semantic tags.
Around each landmark timestamp, we collect a temporal window of nearby frames and retain those whose AnyLoc descriptors \citep{keetha2023anyloc} exceed a similarity threshold, thereby obtaining multiple visually consistent views of the same place.
We then augment these views with camera geometry.
Because correspondence-based odometry is easily disrupted by dynamic objects and screen-fixed overlays in game footage, we instead apply VGGT-Omega \citep{wang2025vggt,vggtomega2026}, a feed-forward geometry model derived from VGGT and trained to handle distractors such as dynamic characters, on-screen UI, and subtitles.
Operating over sliding windows, VGGT-Omega estimates robust camera poses and aligns them within a unified memory coordinate system.

Because the node may be constructed from multiple videos with overlapping spatial coverage, we merge observations of the same location into canonical nodes.
Each observation $o$ and candidate node $v$ is represented by two descriptors: a visual descriptor $\phi_{\mathrm{vis}}$, computed as a $49152$-dimensional, L2-normalized VLAD over DINOv2 features, and a semantic descriptor $\phi_{\mathrm{sem}}$, computed as a $1024$-dimensional multilingual embedding \citep{xiao2023cpack} of the associated tags and note.
The merge score is
\begin{equation}
  s(o, v) \;=\; \lambda_{\mathrm{vis}}\,
  \underbrace{\operatorname{mean}_{\text{top-}K}\cos\!\big(\phi_{\mathrm{vis}}(o),\, \phi_{\mathrm{vis}}(v)\big)}_{\text{VLAD appearance}}
  \;+\; \lambda_{\mathrm{sem}}\,
  \underbrace{\cos\!\big(\phi_{\mathrm{sem}}(o),\, \phi_{\mathrm{sem}}(v)\big)}_{\text{text embedding}},
\end{equation}
where $\lambda_{\mathrm{vis}}=0.7$, $\lambda_{\mathrm{sem}}=0.3$, and $K=3$.
If $s(o,v)$ exceeds a threshold, $o$ is absorbed into $v$; otherwise it seeds a new node.
The two cues together reduce false merges between visually similar but functionally distinct places, such as repeated rock faces or forest paths.

By combining visual appearance with semantic cues, the node-merging process reduces confusion between visually similar but semantically distinct locations. We then establish graph edges from observed transitions between landmarks, supplemented by connections recovered from intermediate video segments. The resulting topology provides a persistent spatial reference for subsequent localization and route planning.

\paragraph{Online localization and re-anchoring.}
At runtime, the global anchor combines place recognition with continuous visual odometry. Given the current observation, AnyLoc retrieves visually similar reference views and identifies the corresponding topological node $n_t$ when the match is sufficiently confident. Between such recognized landmarks, VGGT-Omega estimates camera motion over overlapping temporal windows. For frame $i$ in window $\mathcal{W}_k$, it predicts a local camera center $\mathbf{c}_i^{(k)}$ and orientation $\mathbf{R}_i^{(k)}$. The local estimate is aligned to the persistent memory through a similarity transform $(s_k,\mathbf{Q}_k,\mathbf{t}_k)$:
\begin{equation}
\hat{\mathbf{p}}_i^{\graphmem}
=s_k\mathbf{Q}_k\mathbf{c}_i^{(k)}+\mathbf{t}_k,\qquad
\hat{\mathbf{R}}_i^{\graphmem}
=\mathbf{Q}_k\mathbf{R}_i^{(k)},\quad i\in\mathcal{W}_k .
\label{eq:vo_coordinate_propagation}
\end{equation}
Here $s_k$, $\mathbf{Q}_k$, and $\mathbf{t}_k$ denote the scale, rotation, and translation that register the local trajectory to the memory coordinate system. Alignment is propagated across overlapping windows following the submap-alignment principle of VGGT-SLAM~2.0 \citep{maggio2026vggtslam2}. When a new landmark is confidently recognized, the current trajectory is re-aligned to its stored geometry, refreshing the global reference. In this way, visual odometry provides smooth local motion, while periodic place-based re-anchoring prevents drift from accumulating over long trajectories.

\paragraph{Route target selection.}
Given the current localized state, the global anchor selects the next route node $n^\ast$ by shortest-path search over the topological graph. A VLM-based route planner \citep{qwen2026qwen35} then reasons over the current observation, recent visual context, the top-down odometry map $M_t$, the task instruction, and the current route state:
\begin{equation}
  (d_t,\subins)
  =\pi_{\mathrm{route}}\!\left(\obs,o_{<t},M_t,n_t,n^\ast,\mathcal{I},s_t\right).
\label{eq:planner_decode}
\end{equation}
Here $d_t$ determines whether the current sub-instruction should be updated, while $\subins$ specifies the semantic intent associated with the next route target. The compact session summary $s_t$ records completed subgoals and visited regions to reduce redundant backtracking. The global anchor ultimately provides $(n^\ast,\subins)$ as the navigation interface to the local anchor.

\subsection{Local visual anchor}
\label{sec:local_anchor}

The local anchor grounds the selected route target by rendering an image-space waypoint onto the input frames rather than encoding its coordinates in the language instruction. A language instruction conveys semantic intent but may remain geometrically ambiguous, while one image-plane coordinate supplies a direction without naming the target. We therefore use $\subins$ to specify \emph{what} to accomplish and, when the projection is valid, a coordinate $\wpt$ to indicate \emph{where} to move.

\paragraph{View-grounded waypoint.}
In training, $(X,Y,Z)$ is the target anchor. It is projected by
\begin{equation}
  \wpt=(x,y)=\left({f_xX}/{Z}+{W}/{2},
  {f_yY}/{Z}+{H}/{2}\right), \qquad Z>0,
\label{eq:waypoint_projection}
\end{equation}
where $(f_x,f_y)$ are the camera focal lengths and $W\times H$ is the image resolution. If the projected point lies outside the image, it is clamped to the frame boundary, preserving a directional cue toward the off-screen target. This image-space grounding converts the global route target into a view-relative reference that can be directly consumed by the local controller.

\paragraph{Waypoint-conditioned action policy.}
We instantiate the local anchor with a multimodal action policy that conditions on recent observations, the active waypoint, and the language sub-instruction. Rather than encoding the waypoint as text, we render it directly onto the input frames, preserving its spatial correspondence with the current scene. During training, the waypoint is obtained from future trajectory points; at runtime, it is projected from the globally anchored target $n^\ast$.

Let $\tilde{o}_i=\operatorname{render}(o_i,\wpt)$ denote an observation marked with the active waypoint. The policy predicts native game controls as
\begin{equation}
  (\Delta\theta_t,\mathbf{kb}_t,e_t)
  =\pi_{\mathrm{act}}\!\left(\tilde{o}_{t-K:t},\subins\right),
\label{eq:local_action}
\end{equation}
where $\Delta\theta_t$ denotes relative mouse motion, $\mathbf{kb}_t$ the keyboard state, and $e_t$ the termination decision. By combining semantic intent with explicit visual grounding, the local anchor turns each route-level target into a directly executable, view-conditioned control objective.

\section{Experiments}
\label{sec:setup}

\paragraph{Implementation details.}
The global anchor uses off-the-shelf VLM endpoints \citep{bai2025qwen25vl,team2023gemini} without gradient updates, AnyLoc at acceptance threshold $0.55$, and VGGT-Omega in windows of 8 frames with overlap 3 at resolution 512. The local anchor is Qwen3.5-4B \citep{qwen2026qwen35}, trained for 30{,}000 steps. Each frame is resized to $448\times 800$. The window holds 20 frames taken every 10 frames from 20\,Hz video. Training uses a cross-entropy loss over the action-token vocabulary: mouse motion is expressed as a relative-angle token, key presses as their corresponding key-letter tokens (e.g., \texttt{W}, \texttt{Space}), and termination as a dedicated \texttt{<stop>} token. Decoded actions are issued to the native keyboard--mouse interface at 20\,Hz, i.e., each action is held for 50\,ms. At inference the policy estimates an action span of variable length rather than a fixed horizon---the span length is decided per decision, not preset---and the span is replayed on the interface action by action at this 50\,ms rate. The two anchors run asynchronously.

\paragraph{Dataset.}
We collect 350 hours of Chapter~1 gameplay from \emph{Black Myth: Wukong} with frame-synchronized keyboard and mouse actions. Annotators segment it into goal-directed clips, each paired with one objective; Gemini \citep{team2023gemini} then verifies each against the footage and discards mismatches and low-quality segments such as CG cutscenes and wall collisions.
We evaluate on four tracks: long-horizon traversal and timed coverage, instruction following on same-area and cross-area splits, a reference comparison on RxR, and ablations of the memory bundle and of the two interface channels.

\subsection{Long-horizon traversal and timed coverage}
\label{sec:longhorizon}

Starting from the Chapter~1 spawn point in \emph{Black Myth: Wukong}, the agent must reach the boss arena with no human intervention, privileged map or pose signal, every step issued through the native keyboard--mouse interface from rendered frames; the route crosses several connected areas that a skilled human completes in about 20 minutes. At test time, each method is allotted at most two hours of wall-clock runtime per run and is evaluated over eight independent runs.

We compare against four zero-shot general-purpose VLMs (GPT-5.5, Claude-ops5, Gemini3.8flash and kimi-k3). This is the track in which \method{} relies on its persistent memory, and both sides do carry an environment prior here, but not the same one: the baselines receive a navigation map in their prompt and may consult the in-game character map, whereas \method{} navigates from the Geometry-guided topological memory of \Secref{sec:global_anchor}, which no baseline is given. The two priors differ in kind, in coverage and in construction cost, and we do not quantify that difference; the table is therefore a systems comparison that isolates neither the dual-anchor design.
No baseline reaches the boss in any run, so its success rate and time are undefined, whereas \method{} succeeds on most runs; the four do not stall in the same way, and the difference is visible only when backtracking is read against coverage---the baseline that turns back least (Gemini3.8flash) is also the one that covers the least route by the end, whereas the one that advances furthest (GPT-5.5) is also the one that retraces most, the signature of committing to a heading and then losing it, and Claude-ops5 and kimi-k3, which commit least over the first 15 minutes, finish between the two. Normalising by progress removes this confound ($R/C_{\mathrm{full}}$: $0.38$ for \method{} against $0.96$, $0.98$, $1.02$ and $1.23$ for GPT-5.5, Claude-ops5, kimi-k3 and Gemini3.8flash), so a stalled agent no longer looks efficient merely because it backtracks little, and \method{} both backtracks least in absolute terms and covers almost the whole route.

\begin{figure}[t]
  \centering
  \begin{minipage}[c]{0.54\textwidth}
    \centering
    \captionof{table}{Long-horizon traversal on Chapter~1 of \emph{Black Myth: Wukong}.
    PCR is route coverage and PCR@15 is that coverage within 15 minutes; PCR-F is the coverage averaged over several runs. RVR is the fraction that advances and then turns back, counting loops and backtracking. TTS is averaged over successful runs only, and a dash means the boss was never reached.}
    \label{tab:longhorizon}
    \scriptsize
    \setlength{\tabcolsep}{3pt}
       \begin{tabular}{lccccc}
    \toprule
    \textbf{Case}
      & \textbf{PCR@15}
      & \textbf{PCR-F}
      & \textbf{RVR}
      & \textbf{Succ.}
      & \textbf{TTS (min)} \\
    \midrule
    GPT-5.5          & 9.3           & 47.6          & 45.5          & --            & --            \\
    Claude-ops5      & 4.3           & 44.0          & 42.9          & --            & --            \\
    Gemini3.8flash   & 14.2          & 31.2          & 38.5          & --            & --            \\
    kimi-k3          & 4.4           & 39.3          & 40.0          & --            & --            \\
    \method{}        & \textbf{30.3} & \textbf{96.9} & \textbf{37.0} & \textbf{62.5} & \textbf{62.29} \\
    \bottomrule
    \end{tabular}
  \end{minipage}\hfill
  \begin{minipage}[c]{0.42\textwidth}
    \centering
    \includegraphics[trim={0cm 0.8cm 0cm 1cm},width=\linewidth,height=4.6cm,keepaspectratio]{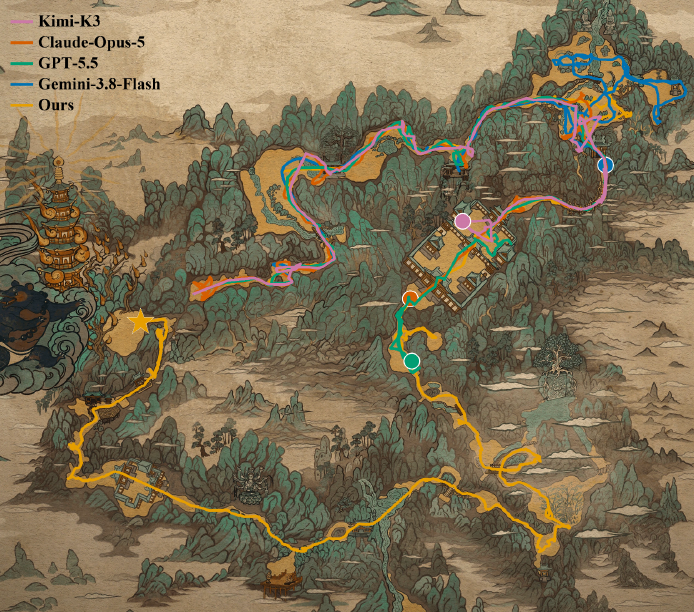}
    \captionof{figure}{Illustrative trajectories on the long-horizon route.}
    \label{fig:paths}
  \end{minipage}
  \vspace{-3mm}
\end{figure}

\subsection{Short-horizon instruction following}
\label{sec:short}

This track isolates the local anchor: the global anchor fixes the route target and sub-instruction, so errors here are grounding and execution errors rather than planning errors. The benchmark has three levels of 50 tasks with five trials each: \emph{easy} tasks use atomic instructions (``run straight to the wooden gate''), \emph{medium} tasks are compositional, requiring a landmark to be recognised and acted on at the right moment, and \emph{hard} tasks come from chapters outside the Chapter~1 collection above.

General-purpose VLMs (Kimi3, Gemini-3.1-Pro, GPT-5.5) emit actions directly from rendered frames without training on our data, while the VLN methods (DualVLN, ActiveVLN) are retrained on our dataset with the same demonstrations, resolution and action space, so the comparison reflects the method rather than the data and matches the training budget of the \method{} controller. All baselines share observation stream, control rate, model-call budget and termination prompt. As in \Secref{sec:longhorizon}, the generalist VLMs are zero-shot single models, so we match neither parameter count, training compute nor number of components.

Table~\ref{tab:difficulty} averages over the 50 tasks of each level and their five trials; \method{} is best on SR, SPL and nDTW at every level, and the margin over the strongest baseline widens with difficulty.
The generalist VLMs reproduce the failure mode isolated in the ablation: their OSR is high relative to their SR, i.e.\ they reach the vicinity without recognising arrival---the stopping criterion the sub-instruction supplies and the waypoint alone cannot express---whereas \method{} attains a comparable OSR with a much smaller OSR--SR gap, so the gain is in converting arrival into success rather than in wandering further.
The trained VLN baselines fail differently: ActiveVLN is competitive on easy but degrades most sharply, the signature of fitting the training area rather than acquiring transferable grounding, whereas DualVLN is uniformly weak, with nDTW not even monotone across levels. \method{} retains $70.6\%$ of its easy SR on hard and remains best in absolute terms.

\begin{figure}[t]
  \centering
  \includegraphics[trim={0cm 0.8cm 0cm 1cm},width=\linewidth]{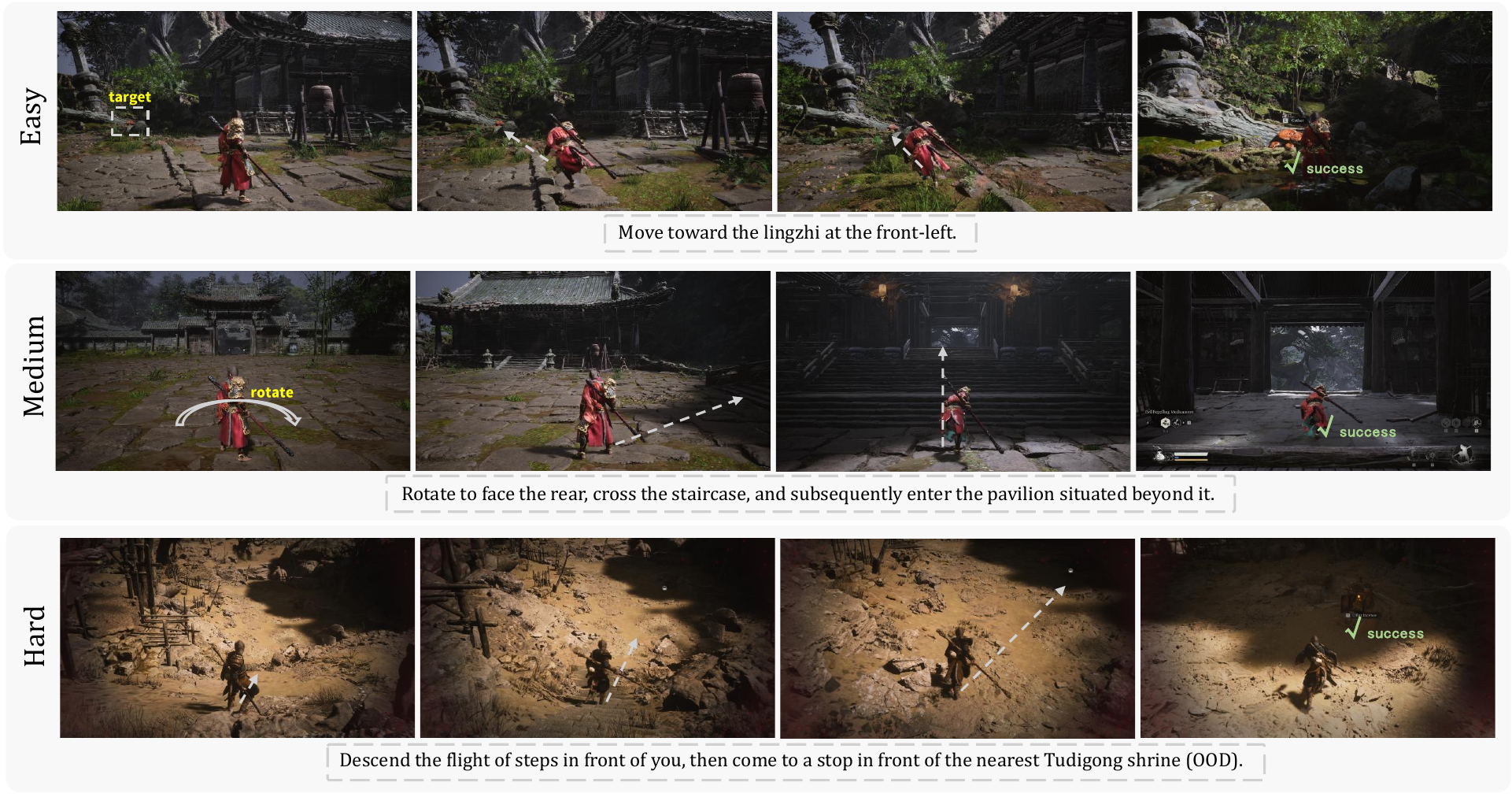}
  \caption{Qualitative rollouts for one easy, one medium, and one hard instruction.}
  \label{fig:examples}
  \vspace{-3mm}
\end{figure}

\begin{table}[t]
\caption{Short-horizon instruction following by difficulty level.
SR and OSR are percentages; higher is better for all metrics.
Best result per column in \textbf{bold}.}
\label{tab:difficulty}
\begin{center}
\scriptsize
\setlength{\tabcolsep}{4pt}
\resizebox{\linewidth}{!}{%
\begin{tabular}{lcccccccccccc}
\toprule
& \multicolumn{4}{c}{\textbf{Easy}} & \multicolumn{4}{c}{\textbf{Medium}} & \multicolumn{4}{c}{\textbf{Hard}} \\
\cmidrule(lr){2-5}\cmidrule(lr){6-9}\cmidrule(lr){10-13}
\textbf{Method} & SR & OSR & SPL & nDTW & SR & OSR & SPL & nDTW & SR & OSR & SPL & nDTW \\
\midrule
\multicolumn{13}{l}{\emph{General-purpose VLMs}}\\[0.4ex]
Kimi3          & 42.2          & 61.4          & 0.391          & 0.440          & 24.4          & 33.6          & 0.236          & 0.402          & 24.0          & 33.2          & 0.230          & 0.387          \\
Gemini-3.1-Pro & 50.6          & \textbf{83.6} & 0.467          & 0.458          & 35.6          & 49.2          & 0.346          & 0.465          & 29.6          & 48.4          & 0.283          & 0.452          \\
GPT-5.5        & 39.8          & 76.8          & 0.365          & 0.386          & 23.6          & 40.4          & 0.195          & 0.324          & 30.0          & \textbf{57.6} & 0.264          & 0.393          \\
\midrule
\multicolumn{13}{l}{\emph{Open-source approach}}\\[0.4ex]
DualVLN        & 15.4          & 36.2          & 0.152          & 0.192          & 12.0          & 19.6          & 0.120          & 0.050          & 10.8          & 38.4          & 0.098          & 0.305          \\
ActiveVLN      & 48.2          & 62.4          & 0.482          & 0.487          & 22.8          & 36.0          & 0.214          & 0.442          & 15.2          & 28.4          & 0.144          & 0.401          \\
\midrule
\method{}      & \textbf{53.8} & 77.2          & \textbf{0.502} & \textbf{0.508} & \textbf{47.6} & \textbf{50.0} & \textbf{0.439} & \textbf{0.547} & \textbf{38.0} & 49.2          & \textbf{0.351} & \textbf{0.533} \\
\bottomrule
\end{tabular}}
\end{center}
\vspace{-3mm}
\end{table}

\subsection{Reference comparison on RxR}
\label{sec:rxr}

The two game tracks test behaviour that no public benchmark reproduces, so we add a third track moving the agent to RxR under the continuous-environment (VLN-CE) setting \citep{ku2020rxr,krantz2020}, English val-unseen, where an episode succeeds when the agent stops within $3$ m of the goal; we report NE (m, lower better), SR, SPL and nDTW (higher better).
The agent receives only the first-person RGB stream---no panorama, depth, odometry or pose---and reaches the VLN-CE action set through a discrete-action adapter. In this new environment it is trained on RxR with only a small amount of data, the same low-data regime as ActiveVLN.
Its graph is built offline from trajectories of the RxR \emph{training} split only: no val-unseen episode, and hence no scan held out for val-unseen, is replayed or observed at construction time---observing val-unseen footage there would void the generalization this split is meant to test.
The memory therefore holds no scan-specific node, view or edge for the environments it is evaluated on in this track: retrieval can only return training-scan nodes, and within a val-unseen episode the global anchor is carried by visual odometry together with the within-episode session summary rather than by a stored map of that scene.
This track consequently does not measure memory-supported localization in unseen scenes, and we attribute none of its numbers to the persistent memory; what it reports is whether grounding and arrival survive when the global anchor has no scene-specific prior to offer, while the memory's contribution is measured in \Secref{sec:longhorizon} and \Secref{sec:ablation}, where a walkthrough of the evaluated environment precedes the episode.
Baseline numbers are quoted and were not rerun with this adapter, so memory construction, control frequency and stopping remain unmatched, and the training-data budget is matched to ActiveVLN's regime rather than to the remaining baselines.

\begin{figure}[t]
  \centering
  \includegraphics[trim={0cm 0.8cm 0cm 1cm},width=\linewidth]{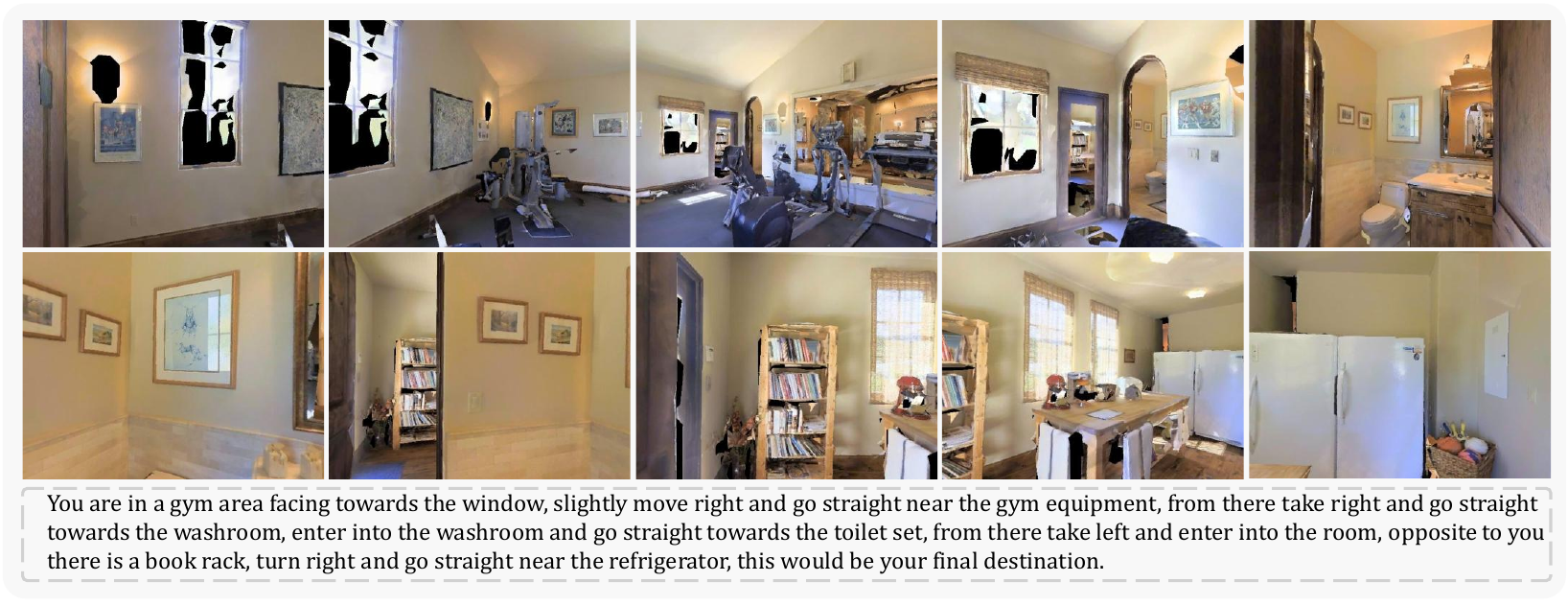}
  \caption{Qualitative on RxR dataset.}
  \label{fig:RxR examples}
  \vspace{-3mm}
\end{figure}

\begin{figure}[t]
  \centering
  \begin{minipage}[t]{0.45\textwidth}
    \centering
    \begin{minipage}[t][36pt][t]{\linewidth}
    \captionof{table}{Comparison on RxR (VLN-CE), English val-unseen.}
    \label{tab:rxr}
    \end{minipage}
    \footnotesize
    \setlength{\tabcolsep}{4pt}
    \resizebox{\linewidth}{!}{%
    \begin{tabular}{lcccc}
    \toprule
    \textbf{Method} & \textbf{NE} $\downarrow$ & \textbf{SR} $\uparrow$ & \textbf{SPL} $\uparrow$ & \textbf{nDTW} $\uparrow$ \\
    \midrule
    Seq2Seq     & 12.1  & 13.9  & 11.9  & 30.8  \\
    NaVILA      & 6.77  & 49.3  & 44.0  & 58.8  \\
    UniNaVid    & 6.24  & 48.7  & 40.9  & --    \\
    StreamVLN   & 6.22  & 52.9  & \textbf{46.0} & \textbf{61.9} \\
    ActiveVLN   & 5.84  & 50.7  & 41.2  & 58.1  \\
    \midrule
    \method{}   & \textbf{5.51} & \textbf{61.65} & 42.12 & 52.56 \\
    \bottomrule
    \end{tabular}}
  \end{minipage}\hfill
  \begin{minipage}[t]{0.51\textwidth}
    \centering
    \begin{minipage}[t][45pt][t]{\linewidth}
    \captionof{table}{Ablation of the global memory and of the two interface channels. PCR@15 is the route-coverage quantity of 15 minutes.}
    \label{tab:ablation}
    \end{minipage}
    \footnotesize
    \setlength{\tabcolsep}{2pt}
    \resizebox{\linewidth}{!}{%
    \begin{tabular}{lccccc}
    \toprule
    \textbf{Config.} & \textbf{PCR@15} & \textbf{SR} & \textbf{OSR} & \textbf{SPL} & \textbf{nDTW} \\
    \midrule
    (A) w/o memory       & 7.50  & 46.9  & 53.8  & 0.444 & 0.551 \\
    \midrule
    (B) $\subins$ only   & 16.9  & 53.6  & 69.2  & 0.513 & 0.624 \\
    (C) $\wpt$ only      & 21.4  & 36.9  & 71.5  & 0.253 & 0.582 \\
    \midrule
    (D) $\wpt + \subins$ & \textbf{32.7} & \textbf{65.7} & \textbf{85.4} & \textbf{0.610} & \textbf{0.629} \\
    \bottomrule
    \end{tabular}}
  \end{minipage}
\end{figure}

Table~\ref{tab:rxr} shows two regimes rather than a smooth ranking: Seq2Seq \citep{krantz2020}, with neither a vision--language prior nor a spatial record, is far behind, while the other four baselines \citep{navila2025,uninavid2024,streamvln2025} cluster tightly (NE $5.84$--$6.77$ m, SR $48.7$--$52.9$), so among methods mapping history directly onto actions the backbone matters less than having an explicit intermediate goal.
\method{} leaves that cluster on both arrival metrics---NE $5.51$ m against $5.84$ for the closest baseline, and SR $61.65$ against $52.9$---but not on path quality: StreamVLN keeps the best SPL ($46.0$ vs.\ $42.12$) and nDTW ($61.9$ vs.\ $52.56$), and \method{} also trails NaVILA and ActiveVLN on nDTW.

What transfers to RxR is thus the ability to arrive, not the shape of the path that gets there (Figure~\ref{fig:RxR examples}).
Two facts of the protocol bound this reading: RxR episodes are two orders of magnitude shorter than our game tracks, so the track exercises grounding and arrival but barely the long-horizon consistency that the persistent global anchor is built for; and the agent reaches the VLN-CE action set only through a discrete-action adapter, with baseline numbers quoted rather than rerun, so control frequency and stopping are unmatched and the path-quality gap is not cleanly attributable.
RxR is therefore a reference point for arrival, not evidence of a path-quality gain.

\subsection{Ablation studies}
\label{sec:ablation}

\begin{figure}[!t]
  \centering
  \includegraphics[trim={0cm 0.8cm 0cm 1cm},width=\linewidth]{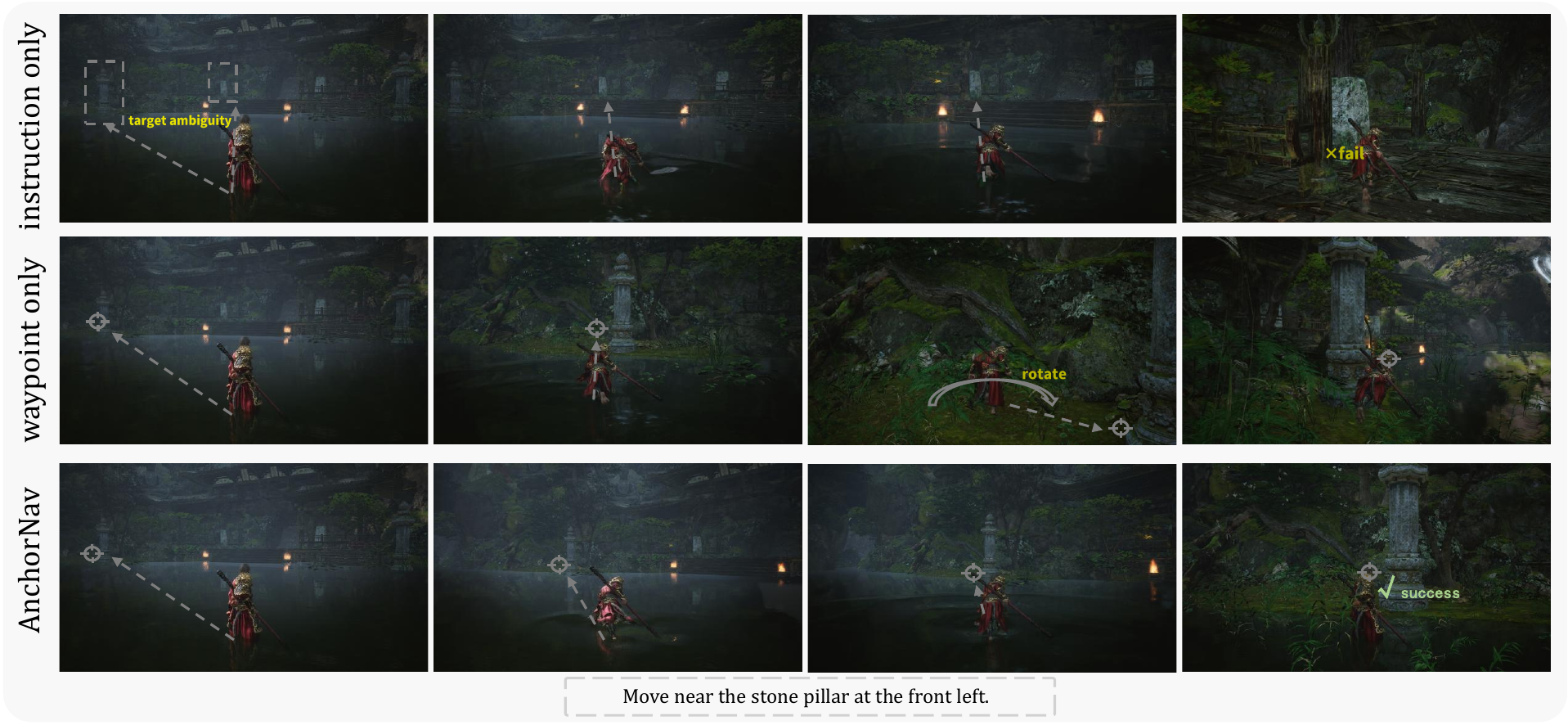}
  \caption{Qualitative rollouts for instruction-only, waypoint-only, and the full interface.}
  \label{fig:channels}
  \vspace{-3mm}
\end{figure}

We ablate two factors with the local-policy checkpoint fixed, namely the persistent global memory (graph, place recognition with periodic re-anchoring, session summary) and the two channels of the mid-level interface, $\subins$ and $\wpt$, giving four configurations: \textbf{(A)} without memory, \textbf{(B)} instruction only, \textbf{(C)} waypoint only and \textbf{(D)} the full system.
All four are evaluated on coverage under a fixed 15-minute budget (PCR@15, 5 runs each) and on instruction following (14 instructions, 10 runs each, macro-averaged); all metrics are higher-is-better.
They are therefore the controlled conditions of this study: they share the same offline video, the same graph construction, the same controller checkpoint and hence the same training budget, and the same evaluation budget, and differ only in the memory bundle and in which interface channel is enabled. (A) is the egocentric-history control with the local controller unchanged, while (B) and (C) are graph retrieval restricted to a single channel.
Re-anchoring is still not isolated: (A) removes it together with the rest of the memory and no condition keeps the graph while switching it off, so the gains are attributed to the memory bundle as a whole rather than to re-anchoring in particular.

Table~\ref{tab:ablation} shows a clean division of labour: the memory governs whether the agent keeps making progress at all, whereas the interface channels govern whether a reached target is also recognised as reached.
Removing the memory (A) collapses coverage and costs most of the SR: with only egocentric frames the planner keeps no record of covered regions and no correction for odometry drift, so it loses its heading and circles back toward the start.
The two channels fail in complementary ways: waypoint-only (C) has the highest OSR among the single-channel variants yet the lowest SR, because a 2D point gives an unambiguous direction but no stopping criterion, so the agent overshoots and terminates at the wrong place or not at all; instruction-only (B) names the target and its completion condition, so it stops correctly but stays geometrically ambiguous when similar landmarks compete or the memory frame has drifted.

\section{Conclusion}

Long-horizon navigation in photorealistic 3D games fails in two separable ways that extending the frame history does not fix: the agent loses its global spatial reference, and it cannot ground a route-level target unambiguously in the current view.
\method{} addresses both through dual-scale anchoring.
A global anchor keeps a persistent topological memory built from gameplay video and periodically re-anchors visual odometry by place recognition; a local anchor writes one image-plane coordinate of the next target into the instruction, so that a single controller input carries both where to move and what arrival means.
Because the two anchors meet only in this narrow interface and run at different timescales, slow route-level reasoning and fast view-grounded control are decoupled rather than traded against each other.
Across the four tracks the two anchors pay off where they were built to: \method{} is the only system that completes the long-horizon route, it leads instruction following at every difficulty level, and the ablation attributes sustained progress to the memory bundle and successful arrival to the language--waypoint interface.

\subsection*{AI use statement}
We used generative AI tools as \emph{components of the proposed system}: a commercial VLM proposes landmark observations and annotates edges during offline graph construction, verifies human-annotated demonstration clips against the source footage during data curation (\Secref{sec:setup}), and serves as the runtime planner.
We additionally used generative AI assistance for code completion and for editing the prose of this manuscript, and all AI-assisted text and code was reviewed and verified by the authors; generative AI was not used to produce research ideas, experimental results or citations without verification, and we take responsibility for the final content of this work.

\bibliography{iclr2027_conference}
\bibliographystyle{iclr2027_conference}


\end{document}